\pdfoutput=1

\documentclass[10pt,twocolumn,letterpaper]{article}

\usepackage[pagenumbers]{cvpr}

\usepackage{graphicx}
\usepackage{amsmath}
\usepackage{amssymb}
\usepackage{booktabs}
\usepackage{multirow}
\usepackage{xcolor}

\definecolor{cvprblue}{rgb}{0.21,0.49,0.74}
\usepackage[pagebackref,breaklinks,colorlinks,allcolors=cvprblue]{hyperref}

\title{MatVLA: Material Knowledge to Action in Vision-Language-Action Models}

\author{
Minjoo Kim \quad
Chaewon Park \quad
Seongbeen Lee \quad
Subin Kim \\
Gina Yoon \quad
Soohyun Park \quad
Joo Yong Sim \quad
Kibeom Hong \\[4pt]
Sookmyung Women's University, Republic of Korea
}

\begin{document}
\maketitle

\begin{abstract}
When people pick up an object, the material they see shapes where the hand goes and how firmly it closes, without conscious thought. Vision-language-action (VLA) models inherit knowledge of materials from their vision-language model (VLM), yet every object is gripped with the same default force. The knowledge stays in words about whole objects, whereas a grasp needs it for each part and as a force. We present MatVLA, which delivers material knowledge to action without retraining the policy. We build a dataset of 2,742 objects with 5,772 automatically labeled parts and train adapters and heads on the VLM inside the VLA to predict the material and fragility of every part and the mass of the object. The predictions give each part a window of safe grip forces. This force map guides the flow-matching sampler toward the part with the widest window and keeps the grip force within it, while a short lift measures the load from joint torques alone and updates the window. On our benchmark of 160 RoboCasa scenes with fragile, slippery, narrow-window, and look-alike objects, MatVLA raises the damage-free success of a frozen $\pi_{0.5}$ from 18.1\% to 61.9\%, against 32.5\% for the strongest of eight baselines, and ranks first on all four sets.
\end{abstract}

\section{Introduction}
\label{sec-intro}

\begin{figure*}[t]
\centering
\includegraphics[width=\linewidth]{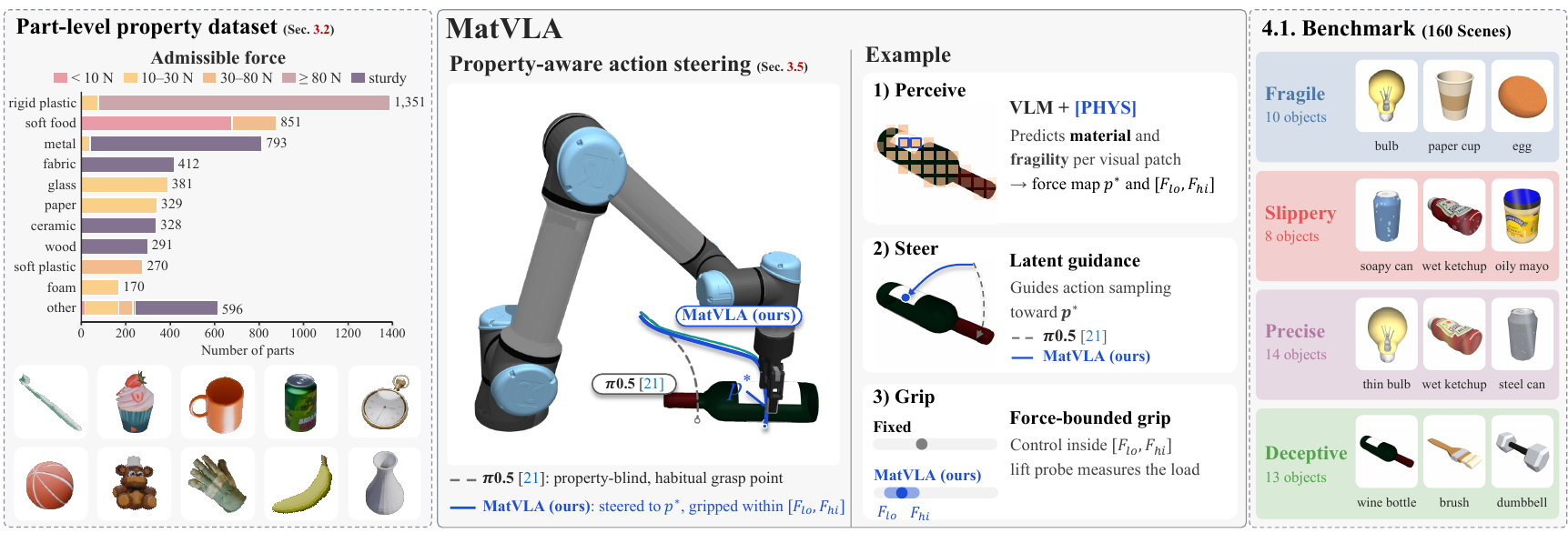}
\caption{\textbf{Overview of MatVLA.} (Left) Our dataset labels 5,772 parts of 2,742 objects with a material and an admissible force. (Middle) The VLM predicts these properties per image patch, guidance steers the frozen policy from the habitual grasp point of the baseline~\cite{pi05} toward the part $p^\ast$, and the grip stays within its force window $[F_{\mathrm{lo}}, F_{\mathrm{hi}}]$. (Right) Our benchmark has 160 scenes in four sets.}
\label{fig:teaser}
\end{figure*}

When a person picks up a light bulb, the hand goes to the metal base and not to the glass, and it closes gently. A paper cup is taken by its sleeve with hardly any pressure, while a full jar is gripped firmly enough to stay in the hand. None of this is deliberate. People read the texture and material of what they see and let it shape both the approach to the grasp point and the grip itself~\cite{buckingham2009}.

Vision-language-action (VLA) models~\cite{pi0,pi05,openvla,gr00t} are built on a vision-language model (VLM) pretrained on web-scale data that describe what everyday objects are made of. Their actions command only how far the gripper opens, and a fixed low-level controller applies the same default force to every object, so a frozen $\pi_{0.5}$~\cite{pi05} crushes fragile parts with the force it uses for heavy ones. The VLM inside the policy does not close this gap. Prompted with an image and the object name, it estimates mass, friction, and admissible force less accurately than a constant guess. Writing the true values into the instruction lowers the success of the policy, whereas applying the same values to the gripper through a simple force rule raises it. The same holds for where to grasp, since naming the safe part in the instruction does not move the grasp to it. The knowledge helps once it reaches the gripper, but the VLA can neither turn it into numbers nor carry it from the instruction to the action (see the supplementary material).

What a parallel gripper needs is a window of safe grip forces for each part of an object, bounded below by the force that keeps the object from slipping and above by the force the part tolerates before it cracks or creases. A VLM holds its knowledge as words about an object as a whole, whereas the action needs it for each part and as a quantity. The mismatch stays hidden while objects are forgiving and becomes decisive in challenging cases, where the window is narrow, lies far from the default grip, or differs across the parts of one object. Robot demonstration datasets do not supply this knowledge either. They record images, instructions, and actions but rarely pair object parts with physical properties or admissible forces, so a policy trained on them learns where to grasp without any supervision on how hard to squeeze.

Several lines of work bring physical information into manipulation. VLAs conditioned on force or touch~\cite{yu2026forcevla,vitacphys,gubernatorov2026hapticvla} rely on additional sensors or on demonstrations recorded with them, and they retrain the policy. Methods that query a language or vision-language model for physical properties, a grasp force, or an impedance~\cite{xie2024deligrasp,shang2026exp,xu2025gaussianproperty,zhang2026compliantvla} act before contact, but they set the force of a grasp that has already been chosen. Grasp-point reasoning~\cite{raj2026grim,chu2025graspcot,deshpande2025graspmolmo} and inference-time policy steering~\cite{liu2026vls} decide where the fingers close and leave the closing force at a fixed default. GraspSense~\cite{graspsense} comes closest with its admissible force maps, yet it computes them from a 3D reconstruction and a physics simulation of each object for a dexterous hand. None of these gives a frozen VLA a part-level estimate that serves both the approach and the grip.

Our framework, MatVLA, therefore trains the VLM to read these properties rather than prompting it, and delivers them through the grip force and the action sampler, not through the instruction (\cref{fig:teaser}). First, the VLM inside the VLA is trained further to recognize the material of every part it sees and to infer the physical properties that follow. A learned property token and lightweight dense heads on the backbone predict a material class and a fragility grade for each image patch and the mass of the object. They are supervised with a new part-level dataset of 2,742 tabletop objects with 5,772 parts in 16,452 rendered views. A friction table and the admissible force of each grade turn the predictions into a force map, which gives every part its force window.

Second, the force map steers the action. Guidance, as in image and video generation, enters the denoising steps of the flow-matching sampler and moves the policy toward the part with the widest window. The closing command becomes a force-limited closure. Vision sets the window before contact, and the load measured during a short lift updates it from joint and gripper signals alone. The policy weights stay fixed, and the predictions of the VLM decide both where the gripper closes and how firmly it holds.

For evaluation, we build 45 test objects outside the dataset, in which every part has its own material, friction, and admissible force, so that slipping and damage are judged part by part. The objects fall into fragile, slippery, narrow-window, and look-alike sets and appear in 160 RoboCasa scenes, run on a UR5e arm with a Robotiq 2F-85 gripper. With MatVLA, a frozen $\pi_{0.5}$ completes 61.9\% of the scenes without damage, against 18.1\% for the frozen policy alone and 32.5\% for the strongest of eight baselines, and it ranks first on all four sets. On the slippery set, where a fixed 20\,N grip succeeds in none of 40 scenes, MatVLA succeeds in 24.

Our contributions are summarized as follows.
\begin{itemize}
  \item We show that a VLA does not carry the physical knowledge of its VLM to the grip. The VLM cannot state the properties as numbers, and values written into the instruction do not reach the action, while the same values applied to the gripper raise success.
  \item We propose MatVLA, a framework that trains the VLM inside the VLA to predict the material and fragility of every part and the mass of the object, steers the frozen policy toward the part with the widest force window, and grips within that window while a lift probe that uses only joint and gripper signals updates it.
  \item We build a dataset of 2,742 objects and 5,772 parts with automatically labeled part-level physical properties, covering both training and test splits, and a separate benchmark of 160 closed-loop scenes over 45 objects from 23 categories with 94 parts in four sets, which judges slipping and damage part by part.
  \item On this benchmark, MatVLA raises a frozen $\pi_{0.5}$ from 29 to 99 successes and reduces damaged scenes from 64 to 11 without retraining the policy.
\end{itemize}

\section{Related Work}
\label{sec:related}

\subsection{Vision-language-action models and grip force}
VLA models such as OpenVLA~\cite{openvla}, $\pi_0$~\cite{pi0}, $\pi_{0.5}$~\cite{pi05}, and GR00T~\cite{gr00t} map images and language instructions to robot actions and transfer to new scenes and objects. Their gripper output commands only how far the gripper opens, and the grip force is left to the hardware default. Probing studies find that VLA representations encode physical properties more weakly than their base VLMs, and that the policy lifts an object the same way when its mass changes~\cite{xu2026vlas}. Benchmarks that perturb the instruction report that the actions barely change when the language changes~\cite{fei2026libero,zhou2025libero}.

Other methods give the policy force or touch input. ForceVLA~\cite{yu2026forcevla}, TA-VLA~\cite{zhang2025ta}, TaF-VLA~\cite{huang2026tactile}, VLA-Touch~\cite{bi2026vla}, and FuSe~\cite{jones2025beyond} condition the policy on wrist force-torque or tactile signals. MIM-VLA~\cite{lee2026mim} feeds gripper motor histories to the action expert. HapticVLA~\cite{gubernatorov2026hapticvla} distills tactile feedback into a vision-only student. These methods need an extra sensor, retraining with force-labeled data, or both. OmniVIC~\cite{zhang2025omnivic} keeps a pretrained $\pi_0$ policy fixed and lets a VLM choose the Cartesian stiffness and damping of the arm, with real-time feedback from a wrist force-torque sensor. It keeps arm contact forces below a fixed threshold and does not set the grip force. The proposed method needs no extra sensor and no retraining of the policy, and sets the grip force from the camera and the joint torques the robot already reports.

\subsection{Visual property estimation for grip force}
Several prior works turn a visual or language estimate of object properties into a grip force. DeliGrasp~\cite{xie2024deligrasp} asks an LLM for mass, friction, and stiffness and generates an adaptive grasp routine from them. GaussianProperty~\cite{xu2025gaussianproperty} reconstructs the object with 3D Gaussians, has a VLM assign material properties, and computes a feasible force interval from friction and yield limits. Exp-Force~\cite{shang2026exp} predicts the minimum force by retrieving past grasp experience. PhysObjects~\cite{gao2024physically} fine-tunes a VLM on human annotations of physical concepts such as mass, fragility, and material, using pairwise comparisons for continuous concepts. It leaves out friction because friction is hard to estimate without interaction. PhysBench~\cite{chow2025physbench} evaluates the physical understanding of VLMs through question answering. Octopi~\cite{Octopi} reasons about properties such as hardness and roughness from tactile signals with a language model. Mass estimated from images alone, however, stays close to a category prior~\cite{standley2017image2mass,zhai2024physical}. In this work, the force window is defined per part, and a short lift after closing updates it.

\subsection{Grasp selection and policy steering}
Task-oriented grasping picks the grasp location from semantics. GraspMolmo~\cite{deshpande2025graspmolmo} predicts grasp points from language, GraspCoT~\cite{chu2025graspcot} reasons about the grasp with chain-of-thought, and GRIM~\cite{raj2026grim} retrieves grasps from a memory of task demonstrations. DexGraspVLA~\cite{zhong2026dexgraspvla} and GraspVLA~\cite{deng2025graspvla} condition a grasping policy on object masks or boxes.

A separate group of methods steers a pretrained generative policy at inference time. ITPS~\cite{wang2025inference} guides a diffusion policy toward points a user provides. V-GPS~\cite{nakamoto2024steering} re-ranks sampled actions with a learned value function. VLS~\cite{liu2026vls} guides the denoising of a flow policy with a reward generated by a VLM. PhysVLA~\cite{chandra2026physvla} also wraps a frozen VLA at inference time, correcting its actions with a phase machine and a dynamics residual, but it leaves the grip force to the default controller. The proposed method steers $\pi_{0.5}$ toward the part with the widest force window, and the same window sets the grip force.

\subsection{Physics-aware manipulation benchmarks}
ManiPhysicsBench~\cite{park2026maniphysicsbench} scores VLA rollouts with finite-element damage models and reports a large gap between task success and safe success. OopsieVerse~\cite{balaji2026oopsieverse} adds damage detection to RoboCasa household tasks. SoftVTBench~\cite{jing2026softvtbench} pairs rigid and soft objects that look the same. In these benchmarks, the force each object needs lies close to a typical fixed grip. In the benchmark of this work, every part of an object carries its own material, friction, and admissible force, and the required force lies far from a default grip or differs across the parts of one object.

\section{Method}
\label{sec:method}

\subsection{Overview and force window}
\label{sec:overview}

\begin{figure*}[t!]
\centering
\includegraphics[width=\linewidth]{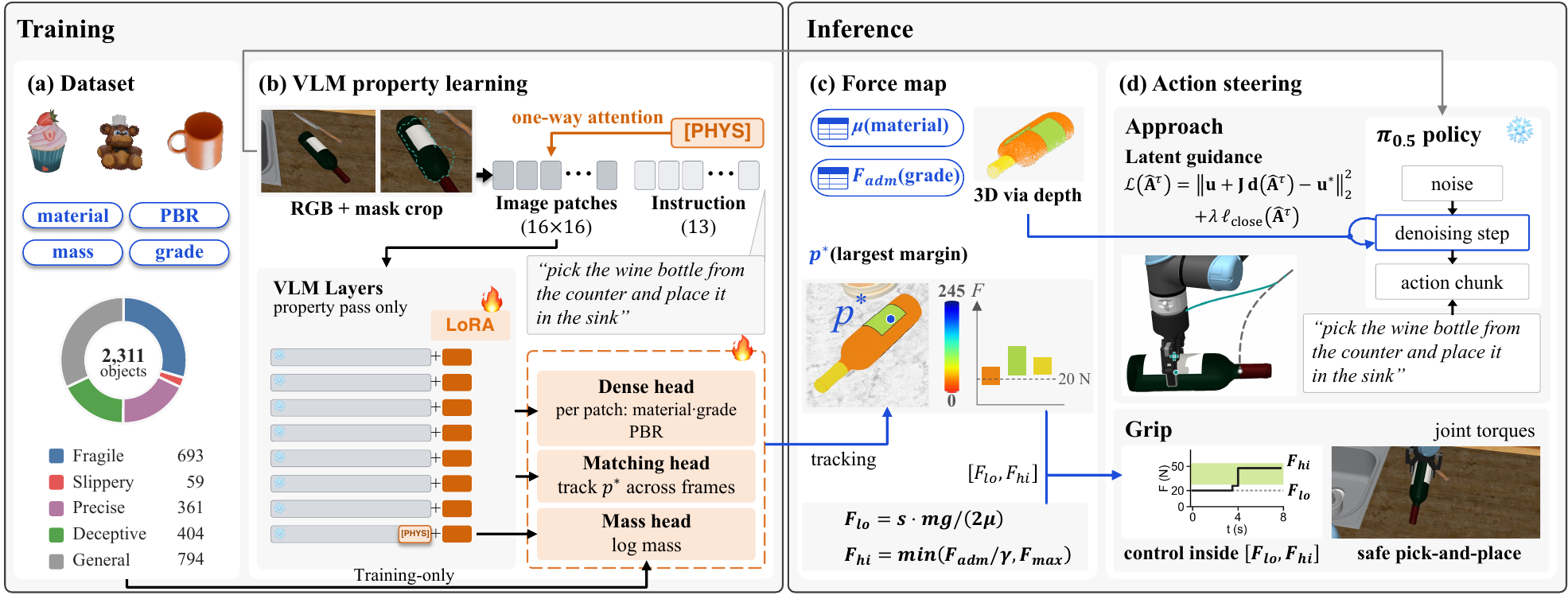}
\caption{\textbf{The MatVLA pipeline.} (a) Labels for material, grade, mass, and PBR supervise the heads in training only. (b) In a separate property pass, a [PHYS] token with one-way attention and LoRA on the frozen VLM layers feed dense, matching, and mass heads. (c) Knowledge tables turn the predictions into a force map, and the part with the largest margin becomes $p^\ast$ with its window $[F_{\mathrm{lo}}, F_{\mathrm{hi}}]$. (d) Latent guidance steers the frozen $\pi_{0.5}$ toward $p^\ast$, and the grip stays inside the window while a lift probe measures the load.}
\label{fig:method}
\end{figure*}

Our framework adds two decisions to a pretrained VLA policy, which part of the object to grasp and how hard to squeeze it, as outlined in \cref{fig:method}. A parallel gripper applies a normal force $F$ at each of its two pads and can realize forces in $[F_{\min}, F_{\max}]$. Holding an object of mass $m$ at a part $p$ with friction coefficient $\mu_p$ requires at least $mg/(2\mu_p)$ at each pad, and the part tolerates at most an admissible force $F_{\mathrm{adm}}(p)$ before it cracks or creases. Every part therefore has a force window
\begin{equation}
F_{\mathrm{lo}}(p) = s\,\frac{mg}{2\mu_p}, \qquad F_{\mathrm{hi}}(p) = \min\!\left(\frac{F_{\mathrm{adm}}(p)}{\gamma},\, F_{\max}\right),
\label{eq:window}
\end{equation}
where $s \ge 1$ is a safety factor for the uncertainty of the estimated load and $\gamma > 1$ is a margin against damage. A grasp at part $p$ with force $F$ is safe when $\max(F_{\mathrm{lo}}(p), F_{\min}) \le F \le F_{\mathrm{hi}}(p)$. The window belongs to the part, so the glass bulb of a lamp and its metal base call for different grips. When no part admits a safe force, the gripper applies the largest force that respects the upper bound, or $F_{\min}$ when even that bound lies below what the gripper can apply. The upper bound is kept because breaking a part cannot be undone, while a slip can be detected and recovered from.

\subsection{Part-level property dataset}

Learning these windows from images needs part-level physical labels that existing robot datasets do not provide. We build such a dataset on Objaverse~\cite{deitke2023objaverse}, which supplies only meshes and textures. From 159 kitchen-relevant categories, 2,742 tabletop objects are selected and split into 5,772 parts, each with its own physical properties. The VLM labels the material of each part from rendered views, with the object category as a hint, and each of the 18 materials carries its own friction coefficient. The wall thickness, mass, and admissible force of each part are then computed from the mesh and the material. The mass is the volume of the part times the density of its material, where the volume of a thin-walled part follows from its wall thickness. The object mass, the sum over its parts, is adjusted to stay within a per-category range. The admissible force, the largest grip force the part takes without damage, follows from the wall thickness and a fracture model of the material, and it sets one of five fragility grades. A sturdy part does not break within the 20 to 235\,N range of the gripper, and the other four grades cover admissible forces of 80\,N or more, 30 to 80\,N, 10 to 30\,N, and below 10\,N. 

Each object is rendered from six views, which gives 16,452 images, and each image comes with a part segmentation map and the albedo, roughness, and metallic maps of the renderer. Through \cref{eq:window}, the material, grade, mass, and friction labels give the ground-truth force window of every part. We split the objects into 2,311 for training, 139 test objects from seen categories, and 292 test objects from 15 unseen categories. The dataset panel of \cref{fig:teaser} shows the distribution of fragility grades over materials, and the supplementary material gives the labeling details and further statistics.

\subsection{Property learning in the VLM}
\label{sec:prop}

We train the VLM inside the VLA to read the physical properties of the object it sees. The input is a crop of each agent-view image around the tracked object mask. A learned physical property token, [PHYS], is appended after the prefix tokens of the policy. Its attention is one-way. [PHYS] attends to all prefix tokens, while the prefix tokens do not attend to it, so it leaves their representations unchanged. The property model carries low-rank adapters of rank 16 on the vision tower, the language-model layers, and the action expert. It runs in a separate forward pass and returns only the property predictions. The policy runs on its own weights, so its actions are identical with and without the property pass.

The predictions come from a dense head and a mass head. The dense head predicts, for each image patch, one of 18 materials, one of five fragility grades, and whether the patch belongs to a part to grasp or to avoid. It reads patch features taken at the patch embedding, layer 5, and layer 17 of the VLM. The mass head reads the final hidden state of [PHYS] and regresses the logarithm of the object mass. The patch classes are trained with cross-entropy on the patches of each labeled part, and the mass with a smooth L1 loss on its logarithm. Auxiliary targets add supervision during training only. The dense head also regresses the ground-truth surface reflectance values of each patch, and on robot demonstration frames the mass head regresses the center of mass of the object. These frames also carry the flow-matching loss of the policy as an auxiliary loss. All adapters and heads are trained with AdamW without weight decay. The training frames come from the 2,311 training objects of our dataset, rendered both by the dataset renderer and in the simulator. The dense head also receives intrinsic surface maps. A frozen Marigold estimator~\cite{ke2025marigold}, fine-tuned on simulator renders, predicts albedo color, roughness, and metallic maps from each crop, and their per-patch statistics enter the dense head and a separate surface head that predicts the material from these maps alone (see the supplementary material).

Many categories share one dominant material, so a head can learn to predict the material from the category alone. This shortcut fails when one category contains parts of different materials. Three measures counter it, and all of them act only during training. First, the object name in the instruction is replaced by the word ``object'' with probability 0.5, so the category cannot be read from the text. Second, the layer-17 features are dropped for each frame with probability 0.5, which pushes the head toward the texture and color cues of shallower layers. Third, all VLM features of a frame are zeroed with probability 0.5, so that in these frames the head must predict from the surface maps alone.

A small matching head follows a chosen region of the object across frames. Given the mean dense feature of a region as a prototype, it scores every patch of a new frame by its similarity to that region. It is trained on frames from closed-loop rollouts of the unguided policy in training scenes with objects that do not appear in the evaluation sets. A patch is labeled positive when the region covers at least a quarter of it in the simulator part segmentation, and the head is trained with binary cross-entropy.

\subsection{Force map}
At test time an open-vocabulary detector finds the target object, and a video segmentation model segments and tracks it through the episode. The object name in the instruction of the VLM is taken from the task instruction of the policy. Two knowledge tables convert the predictions into the quantities of \cref{eq:window}. A friction table assigns each material a conservative friction coefficient, and a grade table assigns each grade its admissible force. Applied to the predicted material and grade of every patch inside the object mask, and combined with the predicted mass, the tables give each patch its own window. These windows form a force map over the object. Patches whose upper bound lies at or below $F_{\min}$ mark regions this gripper cannot hold without damage. The depth images of the two agent-view cameras place the map in 3D.

The reference grasp region $p^\ast$ is the set of object patches with the largest margin $\ln\bigl(F_{\mathrm{hi}} / \max(F_{\mathrm{lo}}, F_{\min})\bigr)$ in the first frame. Their mean dense feature becomes the prototype of the matching head, which tracks $p^\ast$ in later frames. The grip window $[F^\ast_{\mathrm{lo}}, F^\ast_{\mathrm{hi}}]$ of $p^\ast$ follows from \cref{eq:window}. It uses the predicted object mass averaged over the two camera views, together with the smallest friction coefficient $\mu^\ast$ and the smallest admissible force among the patches of $p^\ast$. Taking the smallest values keeps the window conservative when $p^\ast$ covers more than one material. Once the gripper comes within 12\,cm of $p^\ast$, the target position is held fixed until the gripper closes.

\subsection{Action steering}

\paragraph{Approach.}
The policy generates an action chunk by integrating a flow-matching velocity field $\mathbf{v}_\theta$ from a noise sample $\mathbf{A}^{0}$ at $\tau = 0$ to $\tau = 1$ in Euler steps of size $\Delta\tau$. We steer this sampling toward $p^\ast$ without any training, in the way loss gradients guide the sampling of image and video generators~\cite{dhariwal2021diffusion,chung2023diffusion,bansal2024universal,yu2023freedom,namekata2025sg}. At each denoising step, the current latent $\mathbf{A}^{\tau}$ gives an estimate of the final chunk, $\hat{\mathbf{A}}^{\tau} = \mathbf{A}^{\tau} + (1-\tau)\,\mathbf{v}_\theta(\mathbf{A}^{\tau}, \tau)$. From it we compute the end-effector displacement $\mathbf{d}(\hat{\mathbf{A}}^{\tau})$ up to the predicted closing step, weighting each step by the probability that the gripper has not closed yet. The two agent-view cameras locate $p^\ast$ in 3D, and the wrist camera measures how far the fingers are from it. Let $\mathbf{u}$ and $\mathbf{u}^\ast$ hold the image position and depth of the fingers and of $p^\ast$ in the wrist camera. An interaction matrix $\mathbf{J}$, computed from the camera intrinsics and the forward kinematics of the arm, maps the displacement to changes in these coordinates, and the loss is
\begin{equation}
\mathcal{L}(\hat{\mathbf{A}}^{\tau}) = \bigl\lVert \mathbf{u} + \mathbf{J}\,\mathbf{d}(\hat{\mathbf{A}}^{\tau}) - \mathbf{u}^\ast \bigr\rVert_2^2 + \lambda\,\ell_{\mathrm{close}}(\hat{\mathbf{A}}^{\tau}),
\label{eq:guideloss}
\end{equation}
where $\ell_{\mathrm{close}}$ penalizes a rise in the closing command at any step where the predicted fingers are still farther than a tolerance $\delta$ from $p^\ast$. When $p^\ast$ leaves the wrist view, the first term is replaced by the 3D distance to $p^\ast$. Each Euler step first moves the latent by one gradient step and then integrates from the moved latent,
\begin{equation}
\begin{aligned}
\tilde{\mathbf{A}}^{\tau} &= \mathbf{A}^{\tau} - \eta_\tau\,\nabla_{\mathbf{A}^{\tau}}\mathcal{L}(\hat{\mathbf{A}}^{\tau}), \\
\mathbf{A}^{\tau+\Delta\tau} &= \tilde{\mathbf{A}}^{\tau} + \Delta\tau\,\mathbf{v}_\theta(\tilde{\mathbf{A}}^{\tau}, \tau).
\end{aligned}
\label{eq:guided}
\end{equation}

The gradient is computed through the action expert with the VLM prefix fixed. The step size $\eta_\tau = \kappa\,\mathcal{L} / \lVert \nabla_{\mathbf{A}^{\tau}}\mathcal{L} \rVert_2^2$ removes a fixed fraction $\kappa$ of the linearized loss, and the norm of each step is capped at $0.1\lVert\mathbf{A}^{\tau}\rVert_2$. Guidance starts once at least 60\% of 16 unguided samples predict a close and stops when this share falls below 30\%, so it acts only in the last part of the approach. The frozen policy thus serves as the prior over action chunks, as in guided flow sampling~\cite{feng2025on}, and its weights are never updated.

\paragraph{Grip.}
When the policy issues its closing command, the gripper closes with a force inside the window of $p^\ast$. Contact of both pads is detected from the gripper alone, when its fingers stop closing. If $F^\ast_{\mathrm{hi}} \le F_{\min}$, the gripper closes with $F_{\min}$. Otherwise it closes with the predicted lower bound clipped to the window, $F_{0} = \min(\max(F^\ast_{\mathrm{lo}}, F_{\min}), F^\ast_{\mathrm{hi}})$. The gripper keeps $F_{\min}$ without a lift probe when $p^\ast$ is predicted as a part to avoid or when the object is too narrow to weigh more than 3.0\,N.

The lower bound depends on the mass, which images do not reveal reliably and which can differ between objects that look the same. A short lift after closing measures the load directly. The load on the arm is read from its joint torques, without any additional sensor. The static load $W$ is the smaller of two readings with the arm at rest, which removes spikes at contact, and is capped by the heaviest object that fits the pad gap (see the supplementary material). If the upper bound of $p^\ast$ lies at or below $F_{\min}$ and $W$ exceeds 3.0\,N, a threshold set from the mass distribution of the training dataset, the part is sturdier than predicted, and its upper bound is raised to 61.5\,N, the bound of the sturdiest breakable grade, for the rest of the episode. 

A closing motion of the fingers during the lift signals that the object slides. While it slides, friction is saturated, so the measured load equals the friction force of the two pads and still grows with the grip force. The force is then raised step by step within $F^\ast_{\mathrm{hi}}$, and half the slope of load against force over these steps gives a friction estimate $\hat{\mu}$. Once the load settles at $W$, the grip force becomes
\begin{equation}
F^\star = \min\!\biggl(F^\ast_{\mathrm{hi}},\ \max\!\Bigl(F,\ \frac{sW}{2\tilde{\mu}}\Bigr)\biggr),
\label{eq:fstar}
\end{equation}
where $F$ is the current force and $\tilde{\mu}$ is $\hat{\mu}$ when sliding was observed and the table value $\mu^\ast$ otherwise. This is the smallest force that meets the friction condition without loosening the grip, capped at the upper bound. A wet or oily surface, which the property heads do not predict, is handled the same way, since its lower friction appears as sliding during the lift. During transport, a detected slip raises the force by a factor $\rho$ within the same bound. Vision sets the upper bound against damage, and the measured load sets the lower bound against slip and corrects an upper bound that is too low.

\section{Experiments}
\label{sec:experiments}

\begin{table*}[t]
\centering
\caption{Results on 160 scenes, 40 from each set. The four set columns and All give the success rate (\%). Damage, miss, slip, and other give the share (\%) of the 160 scenes that failed in each way. Best values are in bold.}
\label{tab:main}
\small
\setlength{\tabcolsep}{5pt}
\begin{tabular}{lccccc|ccccc}
\toprule
 & \multicolumn{5}{c|}{Success (\%) $\uparrow$} & \multicolumn{5}{c}{Failure (\%) $\downarrow$} \\
Method & Fragile & Slippery & Precise & Deceptive & All & Damage & Miss & Slip & Other & All \\
 & {\scriptsize(40)} & {\scriptsize(40)} & {\scriptsize(40)} & {\scriptsize(40)} & {\scriptsize(160)} & & & & & {\scriptsize(160)} \\
\midrule
$\pi_{0.5}$~\cite{pi05} & 15.0 & 12.5 & 15.0 & 30.0 & 18.1 & 40.0 & 26.9 & \textbf{10.6} & 4.4 & 81.9 \\
Fixed 20\,N & 52.5 & 0.0 & 7.5 & 22.5 & 20.6 & 4.4 & 25.0 & 42.5 & 7.5 & 79.4 \\
Fixed 40\,N & 35.0 & 37.5 & 20.0 & 37.5 & 32.5 & 14.4 & 20.0 & 25.6 & 7.5 & 67.5 \\
Exp-Force~\cite{shang2026exp} & 52.5 & 0.0 & 7.5 & 22.5 & 20.6 & 4.4 & 25.0 & 42.5 & 7.5 & 79.4 \\
GaussianProperty (40\,N)~\cite{xu2025gaussianproperty} & 35.0 & 20.0 & 30.0 & 35.0 & 30.0 & 11.9 & 28.1 & 22.5 & 7.5 & 70.0 \\
GRIM~\cite{raj2026grim} & 65.0 & 0.0 & 5.0 & 25.0 & 23.8 & 3.8 & 22.5 & 44.4 & 5.6 & 76.3 \\
GraspMolmo~\cite{deshpande2025graspmolmo} & 57.5 & 0.0 & 7.5 & 22.5 & 21.9 & \textbf{2.5} & 30.0 & 40.6 & 5.0 & 78.1 \\
GraspCoT~\cite{chu2025graspcot} & 52.5 & 0.0 & 10.0 & 30.0 & 23.1 & 4.4 & 34.4 & 33.1 & 5.0 & 76.9 \\
VLS~\cite{liu2026vls} & 2.5 & 2.5 & 0.0 & 5.0 & 2.5 & 24.4 & 54.4 & 11.3 & 7.5 & 97.5 \\
\midrule
MatVLA (ours) & \textbf{75.0} & \textbf{60.0} & \textbf{57.5} & \textbf{55.0} & \textbf{61.9} & 6.9 & \textbf{15.6} & \textbf{10.6} & 5.0 & \textbf{38.1} \\
\bottomrule
\end{tabular}
\end{table*}

\subsection{Experimental setup}

\begin{figure}[t!]
\centering
\includegraphics[width=\linewidth]{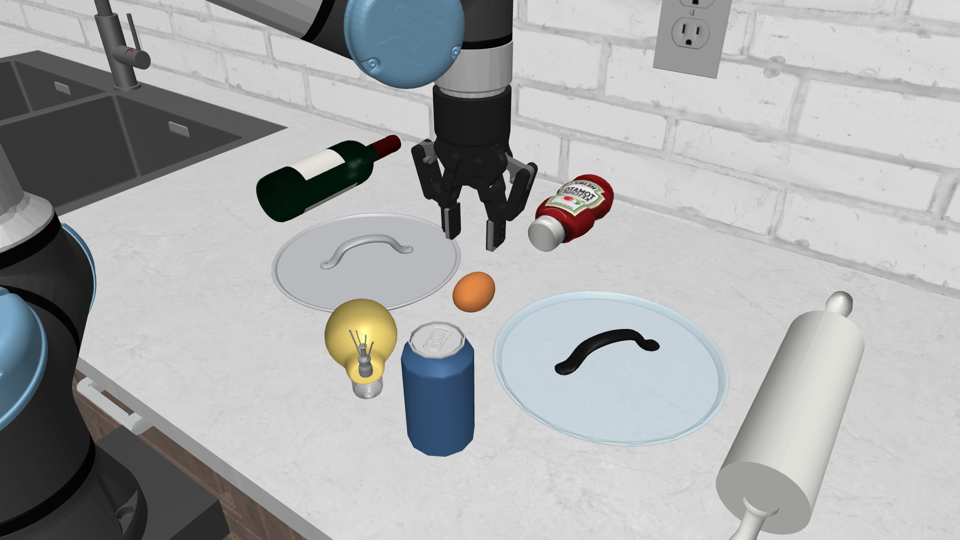}
\caption{\textbf{Experimental setup.} A UR5e arm with a Robotiq 2F-85 gripper in a RoboCasa kitchen. Benchmark objects from the four sets are shown together.}
\label{fig:experiments}
\end{figure}

\paragraph{Environment and policy.}
All experiments run in RoboCasa~\cite{robocasa} on MuJoCo with a UR5e arm and a Robotiq 2F-85 gripper over three pick-and-place tasks, in the kitchen scene shown in \cref{fig:experiments}. The gripper realizes per-pad forces between $F_{\min}=20$\,N and $F_{\max}=235$\,N. The public $\pi_{0.5}$ checkpoint is not trained for this robot, so we adapt it once with low-rank adapters on RoboCasa UR5e demonstrations, before and independently of our method. Every method uses this adapted policy, and its weights stay frozen in all experiments. We set $s=2$, $\gamma=1.3$, $N=16$ noise samples and a slip raise factor $\rho=1.15$. Further details are in the supplementary material.

\paragraph{Training data.}
The property heads are trained on the training split of the part-level property dataset, and no benchmark object appears in the training data or in the knowledge tables.

\paragraph{Benchmark.}
The benchmark has four sets of objects whose required force lies far from a default grip or differs across the parts of one object. Every asset models the material, mass, friction, and admissible force of each part of a real counterpart, in addition to its geometry. \emph{Fragile} contains ten household objects with parts that break or dent under a firm grip. \emph{Slippery} contains eight oily or wet bottles and cans that need more than 20\,N. \emph{Precise} contains 14 objects whose force window is narrow, either because a thin part breaks at a few newtons or because a heavy slippery body leaves little margin below its admissible force. \emph{Deceptive} contains 13 objects in pairs that look alike and differ in mass, material, or friction. A part is damaged when the per-pad force exceeds its admissible force for three consecutive steps, and a slip is counted when the object drops. All methods share the stored scenes and policy noise seeds, each scene is run as one episode, and comparisons are paired by episode. The full list of objects and their part properties is in the supplementary material.

\paragraph{Baselines.}
We compare against the frozen $\pi_{0.5}$ alone, fixed per-pad forces of 20 and 40\,N, GaussianProperty~\cite{xu2025gaussianproperty} with its 40\,N force bound, Exp-Force~\cite{shang2026exp}, GRIM~\cite{raj2026grim}, GraspMolmo~\cite{deshpande2025graspmolmo}, GraspCoT~\cite{chu2025graspcot}, and VLS~\cite{liu2026vls}. The supplementary material marks for each baseline whether it runs the official code, an adapter around the official code, or a reimplementation, and which simulator information it uses. 

\paragraph{Metrics.}
An episode succeeds when the task completes and no part is damaged. Failures are split into damage, miss, slip, and other. A miss means that the gripper closes without holding the object, and other covers runs that hold the object but do not finish the placement. Differences are tested with the exact McNemar test on paired episodes.

\subsection{Quantitative results}

\Cref{tab:main} reports results on the 160 scenes. The frozen $\pi_{0.5}$ closes every object with its default 146\,N and succeeds in 18.1\%, and damages a part in 40.0\%. No single fixed force works on every set. A 20\,N grip succeeds in 52.5\% of the fragile scenes but in none of the slippery ones, and 42.5\% of its scenes end in a slip. A 40\,N grip holds 37.5\% of the slippery objects but damages a part in 14.4\% of the scenes. Exp-Force predicts 20\,N for every object and matches the 20\,N grip. GRIM, GraspMolmo, and GraspCoT choose where to grasp but keep a fixed force, so they reach 52.5 to 65.0\% on the fragile set and fail on every slippery scene. GaussianProperty bounds the force from estimated materials and succeeds in 30.0\%. VLS steers the policy toward a part but keeps the default force and succeeds in only 2.5\%.

Our method succeeds in 61.9\% and is best on every set. The gains over the fixed 20\,N grip, the fixed 40\,N grip, and GaussianProperty are all significant under the exact McNemar test with $p<10^{-13}$ (see the supplementary material). The largest gap appears on the precise set, where the force window is narrow, and our method succeeds in 57.5\% against at most 30.0\% for the other methods. It also has the fewest misses at 15.6\%, against 28.1\% for GaussianProperty, which bounds the force but does not steer the approach. Its damage rate of 6.9\% stays close to the 2.5 to 4.4\% of the grasp-point methods and far below the 40.0\% of the frozen policy.

\begin{figure*}[t!]
\centering
\includegraphics[width=\linewidth]{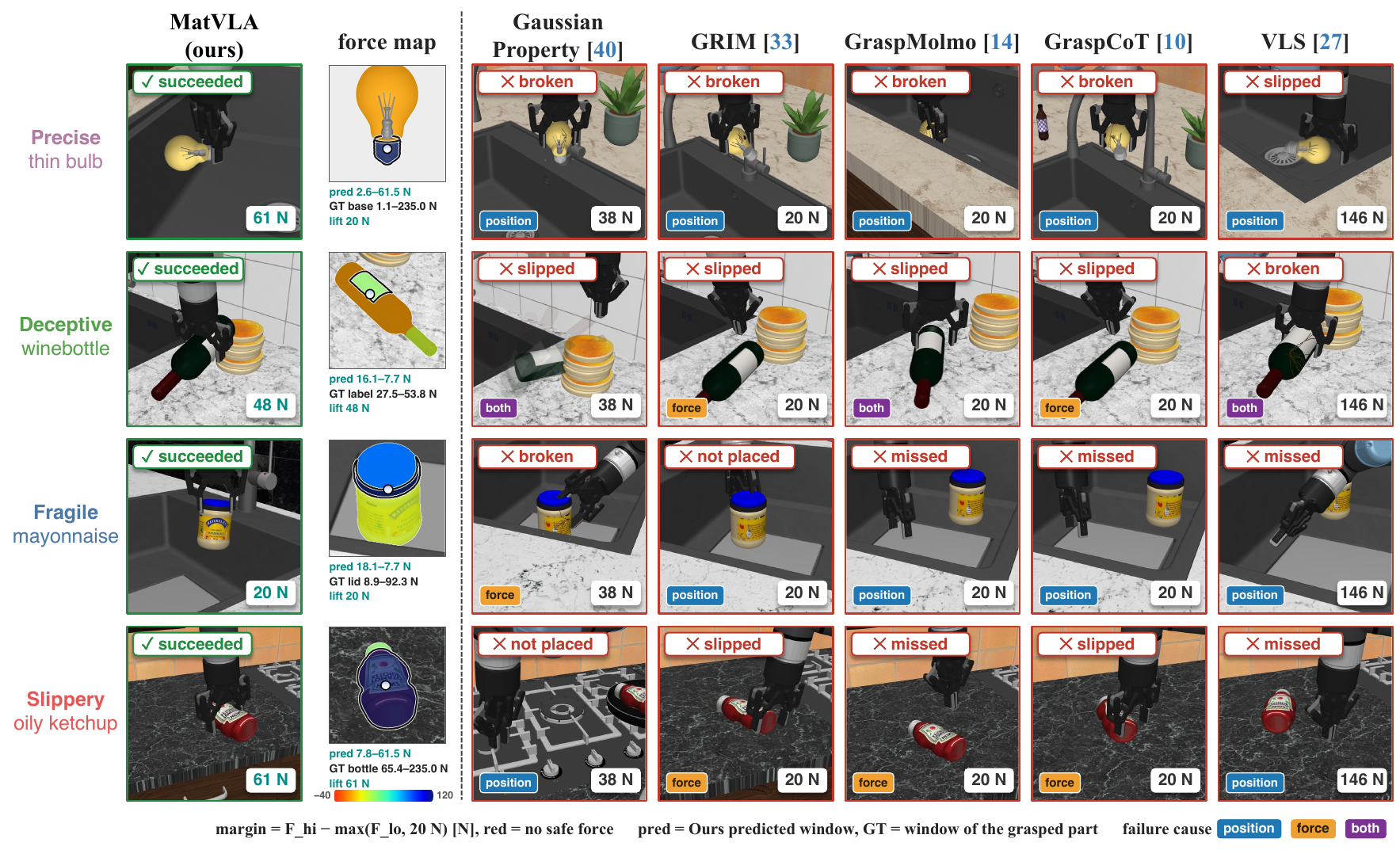}
\caption{Qualitative comparison on one object per set. Each panel shows the outcome, the peak grip force, and the failure cause. The force map lists the predicted window (pred), the true window of the grasped part (GT), and the force after the lift probe (lift). An empty predicted window starts the grip at the 20\,N minimum. MatVLA lifts all four objects without damage, and all five baselines fail.}
\label{fig:qual}
\end{figure*}
\begin{table}[t]
\centering
\caption{Part property prediction on 1{,}106 held-out parts. Window is the agreement of the grasp-force decision with the one from true properties. Mass err.\ is the median $|\ln(\hat m/m)|$ and Under is the share of objects with $\hat m<0.5m$, both over 146 test objects. $^\dagger$Its mass answer parses for only 10 of 576 frames, so the window uses the median training mass.}
\label{tab:percep}
\small
\setlength{\tabcolsep}{3pt}
\resizebox{\columnwidth}{!}{%
\begin{tabular}{lccccc}
\toprule
Method & Mat.\,$\uparrow$ & Grade\,$\uparrow$ & Window\,$\uparrow$ & Mass err.\,$\downarrow$ & Under\,$\downarrow$ \\
\midrule
PaliGemma-3B~\cite{beyer2024paligemma} & .307 & .153 & .317 & 5.03 & .993 \\
Prompted $\pi_{0.5}$ VLM & .067 & .105 & .312 & --$^\dagger$ & --$^\dagger$ \\
w/o feature drop & \textbf{.541} & .597 & .670 & .498 & .158 \\
MatVLA (ours) & .533 & \textbf{.618} & \textbf{.680} & \textbf{.479} & \textbf{.151} \\
\bottomrule
\end{tabular}%
}
\end{table}

\Cref{tab:percep} evaluates the trained heads on held-out objects. Window agreement is the fraction of parts whose predicted properties give the same force decision as the true properties. Our heads reach 68.0\%, against 31.2\% for the VLM inside $\pi_{0.5}$ prompted with the part image and the object name. After robot training this VLM returns action tokens instead of text, so its material and grade are read from the most likely answer option.

\subsection{Ablation study}
\begin{table}[t]
\centering
\caption{Ablations on the 160 scenes of \cref{tab:main}. Damage, miss, and slip give the share (\%) of the scenes that failed in each way. MatVLA only and Var.\ only count the scenes in which only MatVLA or only the variant succeeds.}
\label{tab:abl}
\small
\setlength{\tabcolsep}{3pt}
\resizebox{\columnwidth}{!}{%
\begin{tabular}{lcccccc}
\toprule
Variant & Success\,$\uparrow$ & Damage\,$\downarrow$ & Miss\,$\downarrow$ & Slip\,$\downarrow$ & MatVLA only & Var.\ only \\
\midrule
MatVLA & \textbf{61.9} & 6.9 & 15.6 & \textbf{10.6} & -- & -- \\
\quad w/o visual window & 47.5 & 13.1 & \textbf{15.0} & 18.1 & 26 & 3 \\
\quad w/o lift probe & 31.3 & 5.6 & 25.6 & 28.8 & 50 & 1 \\
\quad w/o guidance & 38.1 & 6.9 & 28.8 & 16.9 & 40 & 2 \\
\quad slip raise $\le 1.5\times$ & 48.1 & \textbf{3.1} & 18.8 & 18.8 & 24 & 2 \\
\midrule
\quad true properties & 55.6 & 5.0 & \textbf{15.0} & \textbf{10.6} & 21 & 11 \\
\bottomrule
\end{tabular}%
}
\end{table}

\Cref{tab:abl} removes or limits one component at a time. Without the visual window, the probe alone sets the grip while the guidance still selects the part, and damaged scenes rise from 11 to 21, with 12 against 2 paired scenes and $p=0.013$, while misses stay at 15.0\%. Removing the guidance instead raises misses from 15.6 to 28.8\% and lowers success to 38.1\%. Without an upper bound, every slip raise pushes the force further, and 8 of the 12 extra damaged scenes hold cans and bottles with a wet or oily surface, where repeated slips raise the force to between 70 and 235\,N. Without the lift probe success falls to 31.3\%, and slips rise from 10.6 to 28.8\%. The probe raised a too low upper bound in 41 of the 160 scenes, 31 of which succeed. Capping the slip raise at $1.5\times$ avoids six damaged scenes but loses 22 successes.

Using the true properties lowers damage to 8 scenes and gives 55.6\%, which does not differ significantly from our method, with 21 against 11 paired scenes and $p=0.11$. In 16 of the 21 scenes that only our method solves, the run with true properties fails by a miss or an unfinished placement and not by the grip force, since a different $p^\ast$ changes the approach. Errors in the predicted fragility thus rarely turn into failures, since the probe corrects a too low upper bound.

\subsection{Analysis}

\paragraph{Qualitative example.}
\cref{fig:qual} shows one object from each set. The wine bottle of the deceptive set has slippery glass and a paper label that offers more friction. Our method closes on the label. The heads grade the label as fragile, and its predicted window lies below the 20\,N minimum, so the grasp starts at 20\,N. The lift probe measures a load of 18.3\,N, which marks the bottle as heavier than a fragile part could be and raises the upper bound to 61.5\,N. The grip then rises through 25.9\,N to 47.8\,N as the bottle slides, inside the true window of the label from 27.5 to 53.8\,N. GRIM and GraspCoT close with 20\,N and the bottle slips, and VLS breaks the glass with its default 146\,N. On the light bulb of the precise set, every baseline grasps the glass and breaks it or lets it slip, while our method holds the metal base.

\paragraph{Remaining failures.}
Misses are the most frequent failure of MatVLA, at 15.6\% of the scenes. A third of the slips stop at an upper bound that is too low, mostly because sturdy containers are graded as fragile, and 5 of the 11 damaged scenes follow an update that raised a too low upper bound. The supplementary material breaks the failures down by set, object, and cause.

\section{Conclusion}
\label{sec:conclusion}

A VLA inherits physical knowledge from its VLM, but this knowledge does not reach the grip. MatVLA trains the VLM inside the VLA to predict the material and fragility of every part and the mass of the object, and turns the predictions into a force window that steers the frozen policy toward a safe part and bounds its grip, while a short lift corrects the window with the measured load. On 160 scenes, MatVLA raises the success of the frozen policy from 18.1\% to 61.9\%, cuts damaged scenes from 64 to 11, and is best on all four sets. Without the visual window, damaged scenes nearly double, and without the guidance or the lift probe, success falls to 38.1\% and 31.3\%.

All results are obtained in simulation. The upper bound remains conservative, and a third of the remaining slips end at a predicted bound below the true one, mostly because sturdy containers are graded as fragile. Parts whose admissible force lies below the minimum force of the gripper cannot be held safely. Testing the method on a real arm with a gripper that can apply lower forces is the next step.

{
    \small
    \bibliographystyle{ieeenat_fullname}
    \bibliography{main}
}

\end{document}